\documentclass[11pt]{article}

\usepackage[preprint]{acl}
\usepackage{times}
\usepackage{latexsym}
\usepackage[T1]{fontenc}
\usepackage[utf8]{inputenc}
\usepackage{microtype}
\usepackage{inconsolata}
\usepackage{amsmath}
\usepackage{amssymb}
\usepackage{amsthm}
\usepackage{booktabs}
\usepackage{graphicx}
\usepackage{xcolor}
\usepackage{enumitem}
\usepackage{xspace}
\usepackage{tikz}
\usetikzlibrary{arrows.meta,calc,positioning,backgrounds}
\usepackage{algorithm}
\usepackage{algpseudocode}

\newtheorem{proposition}{Proposition}
\newtheorem{theorem}{Theorem}
\newtheorem{lemma}{Lemma}

\newcommand{\method}{\textup{\textsc{Triage}}\xspace}
\newcommand{\dep}{\operatorname{dep}}
\newcommand{\supp}{\operatorname{sup}}
\newcommand{\verify}{\mathsf{Verify}}
\newcommand{\accept}{\mathsf{Accept}}
\newcommand{\cov}{\gamma}

\title{Triage: Multiple-Fault Diagnosis for Repairing Verifier-Guided LLM Reasoning}

\author{
    Shan Wang$^{1}$, Jiahao Liu$^{2}$, Yifan Zhao$^{3}$,
    Zihan Zhou$^{1}$, Haoyu Zhang$^{1}$, Mingze Li$^{2}$ \\
    $^{1}$Capital University of Economics and Business \\
    $^{2}$Beijing University of Technology,
    $^{3}$Beijing Jiaotong University \\
    \texttt{\{wangshan,zihanzhou,haoyuzhang\}@cueb.edu.cn} \\
    \texttt{\{jiahaoliu,mingzeli\}@bjut.edu.cn}, 
    \texttt{yifanzhao@bjtu.edu.cn}
}

\begin{document}
\maketitle

\begin{abstract}
When a verifier rejects a step of a language model's reasoning, conflict-directed
search revises one of the steps it read, deciding from this single conflict.
Yet several steps can be wrong at once, failed checks that share a step are
joint evidence against it, and passed checks are evidence too.  We present
\method, which treats repair as multiple-fault diagnosis.  A noisy-OR model of
the verifier makes failures sound conflicts and lets passes only rescale each
step's odds, so the exact posterior depends on the failed checks alone.
\method retracts the steps, with their dependents, that minimize discarded work
per unit probability that no fault remains, which may be several steps or none.
Fault estimates and critic error rates are learned from search logs without
step labels.  We prove that
every admissible repair rule is safe, complete, and terminating.  With
Qwen2.5-7B on five tasks, a third of repaired traces have several faulty
steps.  \method reaches 81.6\% average accuracy, 1.0 point above single-fault
Bayesian repair with 6.8\% fewer tokens and 1.4 above the latest-conflict rule
with 10.8\% fewer.  On repaired traces with two or at least three faulty steps,
it raises the success rate over single-fault repair by 4.2 and 6.0 points.
\end{abstract}

\section{Introduction}
\label{sec:intro}

\begin{figure*}[t]
\centering
\resizebox{\textwidth}{!}{\definecolor{tInk}{HTML}{2E2A5C}
\definecolor{tCoral}{HTML}{D1495B}
\definecolor{tAmber}{HTML}{EDAE49}
\definecolor{tGray}{HTML}{B9B7C4}
\begin{tikzpicture}[font=\small,
  dec/.style={circle, draw=tInk, line width=0.6pt, minimum size=6.6mm, inner sep=0pt, font=\small},
  cand/.style={rectangle, draw=tCoral, dashed, line width=0.6pt, minimum size=6.2mm, inner sep=0pt, font=\small, text=tCoral},
  fac/.style={rectangle, fill=tCoral, minimum size=2.6mm, inner sep=0pt},
  lab/.style={font=\scriptsize, text=tInk},
  ttl/.style={font=\bfseries\small, anchor=west, text=tInk},
  hn/.style={rectangle, rounded corners=1.5pt, draw=tInk, line width=0.5pt, minimum width=13mm, minimum height=6.4mm, inner sep=1pt, align=center, font=\scriptsize},
  row/.style={rectangle, rounded corners=1.5pt, minimum width=56mm, minimum height=5.6mm, inner sep=0pt}]
\node[ttl] at (-0.45,4.15) {(a) Two failed checks share $d_5$};
\foreach \i/\t in {1/40,2/30,3/50,4/60,5/45,6/35}{
  \node[dec] (d\i) at ({(\i-1)*1.0},0.9) {$d_{\i}$};
  \node[lab, anchor=north] at ({(\i-1)*1.0},-0.05) {\t};
}
\node[lab, anchor=east] at (-0.30,-0.22) {tokens};
\node[lab, anchor=east] at (-0.30,-0.62) {$p$};
\foreach \i/\p in {1/.05,2/.15,3/.10,4/.10,5/.25,6/.35}{
  \node[lab, anchor=north] at ({(\i-1)*1.0},-0.45) {\p};
}
\node[dec, line width=1.5pt] at (d5) {$d_5$};
\foreach \a/\b/\h in {1/2/0.30,1/3/0.55,2/4/0.55,3/5/0.55,4/6/0.55}{
  \draw[tGray, line width=0.6pt, -{Stealth[length=1.6mm]}] (d\a.south) to[out=-60, in=-120, looseness=1.0] (d\b.south);
}
\node[cand] (c7) at (1.6,3.25) {$c_7$};
\node[cand] (c8) at (4.4,3.25) {$c_8$};
\node[lab, text=tCoral, anchor=west] at ([xshift=0.5mm]c7.east) {$p{=}.20$};
\node[lab, text=tCoral, anchor=west] at ([xshift=0.5mm]c8.east) {$.20$};
\node[fac] (f1) at (2.6,2.30) {};
\node[fac] (f2) at (4.5,2.30) {};
\node[lab, text=tCoral, anchor=east] at ([xshift=-0.6mm]f1.west) {$C_1$};
\node[lab, text=tCoral, anchor=east] at ([xshift=-0.6mm]f2.west) {$C_2$};
\foreach \f/\x in {f1/c7,f1/d2,f1/d5,f2/c8,f2/d5,f2/d6}{
  \draw[tCoral, line width=0.7pt] (\f) -- (\x);
}
\node[lab, anchor=west, align=left] at (-0.45,3.80) {rejected candidates (dashed) and the steps they read};
\begin{scope}[xshift=7.15cm]
\node[ttl] at (-0.75,4.15) {(b) Posterior over the faulty read steps};
\node[hn, fill=tCoral!14] (top) at (1.9,3.45) {$\{d_2,d_5,d_6\}$\\$.058$};
\node[hn, fill=tCoral!18] (m25) at (0.0,2.35) {$\{d_2,d_5\}$\\$.081$};
\node[hn, fill=tCoral!22] (m26) at (1.9,2.35) {$\{d_2,d_6\}$\\$.098$};
\node[hn, fill=tCoral!52, draw=tAmber, line width=1.5pt] (m56) at (3.8,2.35) {$\{d_5,d_6\}$\\$.246$};
\node[hn, fill=tCoral!8] (s2) at (0.0,1.25) {$\{d_2\}$\\$.034$};
\node[hn, fill=tCoral!78, text=white, draw=tAmber, line width=1.5pt] (s5) at (1.9,1.25) {$\{d_5\}$\\$.345$};
\node[hn, fill=tCoral!22, draw=tAmber, line width=1.5pt] (s6) at (3.8,1.25) {$\{d_6\}$\\$.103$};
\node[hn, fill=tCoral!9, draw=tAmber, line width=1.5pt] (bot) at (1.9,0.15) {$\emptyset$\\$.035$};
\begin{scope}[on background layer]
\foreach \a/\b in {top/m25,top/m26,top/m56,m25/s2,m25/s5,m26/s2,m26/s6,m56/s5,m56/s6,s2/bot,s5/bot,s6/bot}{
  \draw[tInk!45, line width=0.5pt] (\a) -- (\b);
}
\end{scope}
\node[lab, anchor=west, align=left, text=tAmber!70!black] at (2.80,0.15) {retracting $d_5,d_6$\\covers $.730$};
\node[lab, anchor=west, align=left] at (-0.75,-0.55) {faulty members of $\{d_2,d_5,d_6\}$; marginals\\$d_2$: .27, $d_5$: .73, $d_6$: .51};
\end{scope}
\begin{scope}[xshift=12.95cm]
\node[ttl] at (-0.25,4.15) {(c) Triage by cost${}/{}$coverage};
\node[lab, anchor=west] at (0.0,3.62) {retract};
\node[lab, anchor=east] at (3.55,3.62) {cost};
\node[lab, anchor=east] at (4.50,3.62) {cover};
\node[lab, anchor=east] at (5.45,3.62) {ratio};
\foreach \a/\w/\p/\r/\c/\y in {{$d_5,d_6$}/105/.730/144/tAmber!85/3.15,
                               {$d_5$}/70/.380/184/tGray!35/2.62,
                               {$d_2,d_4,d_5,d_6$}/195/1.000/195/tGray!35/2.09,
                               {$d_6$}/60/.139/433/tGray!35/1.56,
                               {$d_2,d_4,d_6$}/150/.271/554/tGray!35/1.03,
                               {nothing (resample)}/25/.035/705/tGray!35/0.50}{
  \node[row, fill=\c, anchor=west] at (-0.1,\y) {};
  \node[lab, anchor=west] at (0.0,\y) {\a};
  \node[lab, anchor=east] at (3.55,\y) {\w};
  \node[lab, anchor=east] at (4.50,\y) {\p};
  \node[lab, anchor=east] at (5.45,\y) {\r};
}
\draw[tGray, line width=0.5pt] (-0.1,0.10) -- (5.5,0.10);
\node[lab, anchor=north west, align=left, text=tInk!75] at (-0.1,0.0)
  {latest conflict alone: retract $d_6$;\\
   backjumping: resample until slot 7 is exhausted};
\end{scope}
\end{tikzpicture}}
\caption{One repair decision of \method.  (a)~Six accepted steps $d_1,\dots,d_6$
with their token counts, reads (grey arcs), and fault probabilities $p$ after
their passed checks.  Two candidates for slot~7 fail: $c_7$ read $d_2$ and
$d_5$, and $c_8$ read $d_5$ and $d_6$, giving conflicts $C_1$ and $C_2$ (red
factors).  (b)~The posterior over which of the read steps are faulty, on the
lattice of subsets of $\{d_2,d_5,d_6\}$, with detection rate $\eta=0.6$; shading
grows with probability.  Retracting $d_5$ and $d_6$ covers the four outlined
sets, with probability $0.730$.  (c)~Candidate retractions, each with its
dependents, ranked by cost (discarded tokens plus 25 for a new candidate) over
coverage.  \method retracts $d_5$ and $d_6$; a rule that looks only at the
latest conflict retracts $d_6$, which leaves the most probable fault, $d_5$, in
place.  Appendix~\ref{app:example} recomputes every number.}
\label{fig:overview}
\end{figure*}

Language models solve more problems when their reasoning is checked step by
step by tools, unit tests, simulators, or symbolic checkers, and repaired where
a check fails \citep{kambhampati2024llmmodulo,lightman2024verify}.  When the
checks are local, a failed check also says \emph{why} it failed: the rejected
step is inconsistent with the earlier steps it read.  This set of steps is a
conflict, and conflict-directed search uses it to decide what to revise
\citep{prosser1993hybrid,dechter1990enhancement}.  Revising an earlier step
invalidates only the steps that depend on it, so dependency-directed
backtracking retracts that step and its dependents and keeps everything else
\citep{stallman1977forward,ginsberg1993dynamic}.

Which steps to retract is decided one conflict at a time.  Conflict-directed
backjumping keeps resampling the rejected step until its values are exhausted
and then returns to the latest step in the conflict; other rules revise the
member that the proposer is least confident about.  These rules make three
assumptions that reasoning traces often violate.  They assume a single fault,
yet a trace can contain two wrong steps, and revising one of them leaves a
conflict that fails again.  They ignore the other checks: two failed checks
that read the same step are joint evidence against it, and every check that a
step has passed is evidence for it.  And they must commit in advance to blaming
either the rejected step or the steps it read.  In
Figure~\ref{fig:overview}, a rule that sees only the latest conflict retracts
$d_6$, which is cheap and the least trusted step, although $d_5$ appears in both
conflicts and is the most probable fault.

These questions are the subject of model-based diagnosis, which computes the
sets of components whose failure explains a set of conflicts and ranks them by
probability \citep{reiter1987theory,dekleer1987diagnosing}.  We bring this view
to repair of language-model reasoning, where a diagnosis must be weighed against
the work its repair discards.  We present \method, which maintains a posterior
over which steps are faulty and retracts the set of steps that is cheapest per
unit probability of removing every fault.  Our contributions are:
\begin{itemize}[leftmargin=*,itemsep=1pt,topsep=2pt]
\item \textbf{A noisy-OR evidence model for checks} (Section~\ref{sec:evidence}).
Each faulty step that a check reads is detected with a calibrated probability.
Failures are sound conflicts, and passes factorize over steps and only rescale
their odds, so the exact posterior depends on the failed checks alone and is
computed in time exponential only in the treewidth of their read sets
(Proposition~\ref{prop:posterior}).
\item \textbf{Repair by cost over coverage} (Section~\ref{sec:repair}).
\method retracts the set of steps, with their dependents, that minimizes the
discarded work divided by the probability that no faulty step remains.  The
rule may retract several steps at once, or none when the rejected step is the
likely culprit.  Every admissible rule is safe, complete, and terminating
(Theorem~\ref{thm:safe}), and the ratio order is optimal when repairs cover
disjoint fault sets (Proposition~\ref{prop:order}).
\item \textbf{Learning fault estimates from search logs} (Section~\ref{sec:learn}).
Fault priors and detection rates are fitted by expectation--maximization from
the outcomes of past searches.  Solved instances label their own steps in
hindsight, without reference answers, and each iteration never decreases the
likelihood of the logs (Proposition~\ref{prop:em}).
\item \textbf{Fallible critics and uncertified checks} (Section~\ref{sec:critics}).
Where no check certifies a conflict, a failed final check enters as a leaky
conflict and a critic's flags as noisy sensors, with learned error rates.  An
uninformative critic leaves the posterior unchanged, and no valid state is ever
pruned.
\end{itemize}
On three tasks with certified checks and two that rely on critics, a third of
failed traces have two or more faulty accepted steps when they are first
repaired.  \method reaches 81.6\% average accuracy with Qwen2.5-7B, 1.0 point
above single-fault Bayesian repair with 6.8\% fewer equivalent tokens, and its
first repair removes every fault in 78\% of traces, more than any single-step
rule can.  On repaired traces with two or at least three faulty steps, its
success rate exceeds single-fault repair by 4.2 and 6.0 points
(Section~\ref{sec:experiments}).

\section{Preliminaries}
\label{sec:prelim}

\paragraph{Decisions.}
An instance $x$ has a finite set of slots, such as named quantities,
intermediate results, or function definitions, and each slot $v$ has a finite
domain $D_v$.  A decision $d$ assigns a value $\mathit{val}(d)\in D_v$ to slot
$v=\mathit{slot}(d)$ and declares the slots $R(d)$ it reads.  A state
$s=(d_1,\dots,d_t)$ is a sequence of decisions on distinct slots, and it is
complete when every slot is assigned.  The key of a decision is
$\kappa(d)=(\mathit{slot}(d),\mathit{val}(d))$, and $K(s)$ is the set of keys of
$s$.  The supports of $d$ in $s$ are the decisions that assign the slots it
reads, $\supp_s(d)$, and $\mathit{tok}(d)$ is the number of tokens generated for
$d$.

\paragraph{Dependents.}
For a set $S\subseteq s$, the dependent closure $\dep_s(S)$ is the smallest set
that contains $S$ and every decision of $s$ with a support in the set; it is $S$
together with everything that transitively reads from $S$.  Retracting
$\dep_s(S)$ leaves every remaining decision with the same supports, because a
decision with a retracted support is itself retracted
\citep{stallman1977forward,ginsberg1993dynamic}.

\paragraph{Checks and conflicts.}
For a candidate $d$ at state $s$, $\verify(x,s\oplus d)$ returns pass or fail,
and $\accept(x,s)$ judges a complete state; neither uses reference answers.  We
assume locality: the verdict on $d$ depends only on $\kappa(d)$ and the keys of
its supports.  We also assume that the verifier never fails a decision of a
valid complete state and that $\accept$ accepts exactly the valid complete
states.  A set of keys $C$ is a \emph{sound core} if no valid complete state
contains all of it.  The \emph{read set} of a check is
\begin{equation}
  A(d)=\{\kappa(d)\}\cup\{\kappa(d'):d'\in\supp_{s\oplus d}(d)\},
  \label{eq:readset}
\end{equation}
and when the check fails, $A(d)$ is a sound core by locality: a valid state
containing it contains a decision with the same key and the same support
keys, whose check fails.  Two other events yield sound cores made only of
accepted keys: a slot whose every value is rejected, which yields the union of
the rejecting cores minus the slot's own keys, and a complete state rejected by
$\accept$, which yields its key set.  A search that caches sound cores may skip
any candidate state that contains one.

\section{\method}
\label{sec:method}

\method keeps the controller of conflict-directed search: the proposer emits one
decision at a time, the verifier checks it, sound cores are cached, and repairs
retract dependent closures.  It changes what happens after a failure.  Instead
of choosing one member of the newest conflict, it diagnoses all the evidence
gathered so far and chooses a repair set
(Algorithm~\ref{alg:triage}).

\subsection{An Evidence Model for Checks}
\label{sec:evidence}

\paragraph{Faults.}
Let $\sigma^\star$ be the valid complete state that the search eventually
reaches.  Every key $k$ proposed during the search is \emph{faulty} if it is not
in $\sigma^\star$, $f_k=\mathbb 1[k\notin K(\sigma^\star)]$.  A sound core
contains at least one faulty key, since $\sigma^\star$ does not contain all of
it.  Faults are a priori independent, with probability $p_k=p_\theta(k)$ given by
the calibrated model of Section~\ref{sec:learn}, and we write
$o_k=p_k/(1-p_k)$ for the prior odds.  As in classical diagnosis
\citep{dekleer1987diagnosing}, independence is a modeling assumption; we do not
model that two values of one slot cannot both be correct.

\paragraph{Detection.}
A check reads the keys $A$ of Equation~\ref{eq:readset}.  Each faulty key in $A$
is detected independently with probability $\eta_\tau$, which depends on the
check type $\tau$, and the check fails if any faulty key is detected:
\begin{equation}
  \Pr[\mathsf{fail}\mid f]=1-\prod_{j\in A}(1-\eta_\tau)^{f_j}.
  \label{eq:noisyor}
\end{equation}
A check whose keys are all correct passes, as the verifier assumptions require,
and a check can pass although it reads a faulty key, because checks are sound
but incomplete.  Cores obtained from exhaustion or from a rejected complete
state enter as clauses $\bigvee_{j\in C}f_j$.

\paragraph{Passes are cheap evidence.}
The likelihood of a pass, $\prod_{j\in A}(1-\eta_\tau)^{f_j}$, factorizes over
keys, as for negative findings in noisy-OR diagnosis networks
\citep{heckerman1989tractable}.  A pass therefore multiplies the odds of each
key it reads by $1-\eta_\tau$, and after all passes the odds of key $j$ are
\begin{equation}
  \tilde o_j=o_j\prod_{a\in\mathcal P(j)}(1-\eta_{\tau(a)}),
  \label{eq:odds}
\end{equation}
where $\mathcal P(j)$ is the set of passed checks that read $j$.  The posterior
over faults given all evidence $E$ is
\begin{multline}
  \Pr[f\mid E]\propto\prod_j\tilde o_j^{\,f_j}
  \prod_{C\in\mathcal C}\Bigl[\textstyle\bigvee_{j\in C}f_j\Bigr]\\
  \cdot\prod_{a\in\mathcal F}\Bigl(1-\prod_{j\in A_a}(1-\eta_{\tau(a)})^{f_j}\Bigr),
  \label{eq:posterior}
\end{multline}
where $\mathcal F$ is the set of failed checks and $\mathcal C$ the set of clause
cores.  Only the failed checks and the clauses couple keys.  Keys that appear
in none of them keep the independent posterior
$\tilde o_j/(1+\tilde o_j)$, and the rest form a small graphical model on which
\method computes exact probabilities by variable elimination
(Proposition~\ref{prop:posterior}, Appendix~\ref{app:inference}).

\subsection{Repair by Cost over Coverage}
\label{sec:repair}

\paragraph{Suspects and repairs.}
After a failure at state $s$, the \emph{suspects} $M$ are the accepted decisions
whose keys appear in a failed check, a clause core, or a leaky conflict
(Section~\ref{sec:critics}).  A repair is a set
$S\subseteq M$: \method retracts $\dep_s(S)$ and proposes a new candidate for the
next unassigned slot.  The empty repair keeps every accepted decision and only
resamples, which is right when the rejected candidates are the likely faults.

\paragraph{Coverage and cost.}
The repair $S$ removes every fault among the suspects if no suspect outside its
dependent closure is faulty.  Its coverage is
\begin{equation}
  \cov(S)=\Pr\bigl[f_{\kappa(m)}=0\ \ \forall m\in M\setminus\dep_s(S)\bigm|E\bigr],
  \label{eq:coverage}
\end{equation}
one probability of evidence in the model of Equation~\ref{eq:posterior}.  Its
cost is the work it discards plus the expected length $c_0$ of a new candidate,
\begin{equation}
  c(S)=c_0+\sum_{d\in\dep_s(S)}\mathit{tok}(d).
  \label{eq:cost}
\end{equation}
\method chooses the admissible repair with the smallest ratio $c(S)/\cov(S)$
among repairs of at most $r$ suspects.  A repair is \emph{admissible} if its
closure contains a member of every clause core in $K(s)$; other repairs have
zero coverage (Lemma~\ref{lem:admissible}).  When a repair later proves
insufficient, the next failure adds evidence and the rule is applied again.

\paragraph{The example.}
In Figure~\ref{fig:overview}, the suspects are $d_2$, $d_5$, and $d_6$.  The
posterior marginals are $0.27$, $0.73$, and $0.51$: $d_5$ explains both
conflicts, and the probability that both $d_5$ and $d_6$ are faulty is $0.246$.
Retracting $d_5$ alone costs 70 tokens and covers $0.380$, while retracting both
costs 105 and covers $0.730$, so \method retracts both, at ratio 144 against
184.  Resampling alone covers only $0.035$, because two candidates that read
different steps have both failed.

\begin{algorithm}[t]
\caption{\method}
\label{alg:triage}
\small
\begin{algorithmic}[1]
\State $s\gets(\,)$; $\mathcal N\gets\emptyset$; $E\gets\emptyset$ \Comment{state, cores, evidence}
\While{budget remains}
  \If{$s$ is complete}
    \If{$\accept(x,s)$} \Return $s$ \EndIf
    \State add clause $K(s)$ to $\mathcal N$ and $E$; \textbf{goto} \textsc{Repair}
  \EndIf
  \State $v\gets$ next unassigned slot
  \State $d\gets$ next untried value of $v$ with $s\oplus d$ free of $\mathcal N$
  \If{no such $d$}
    \State $C\gets$ exhaustion core; \textbf{if} $C=\emptyset$ \Return \textsc{Unsat}
    \State add clause $C$ to $\mathcal N$ and $E$
  \ElsIf{$\verify(x,s\oplus d)=\mathsf{fail}$}
    \State add $A(d)$ to $\mathcal N$; add failed check to $E$
  \Else
    \State $s\gets s\oplus d$; add passed check to $E$ (Eq.~\ref{eq:odds}); \textbf{continue}
  \EndIf
  \State \textsc{Repair}: compute $\Pr[\,\cdot\mid E]$ (Eq.~\ref{eq:posterior})
  \State $S\gets\arg\min\{c(S)/\cov(S): S\subseteq M,\ |S|\le r,\ S\text{ admissible}\}$
  \State $s\gets s\setminus\dep_s(S)$
\EndWhile
\State \Return \textsc{BudgetExceeded}
\end{algorithmic}
\end{algorithm}

\paragraph{Search over repairs.}
The suspects of one failure are few, because they are the accepted decisions
read by failed checks that are still in the state.  \method enumerates repairs of
at most $r$ suspects, merges repairs with the same closure, which have the same
cost and coverage, and evaluates each coverage as a probability of evidence by
one pass of variable elimination.  These computations use no model or verifier
calls.

\subsection{Learning Fault Estimates from Logs}
\label{sec:learn}

\paragraph{Model.}
The prior fault probability of a key is a logistic model,
$p_\theta(k)=\mathrm{logit}^{-1}(\theta^\top\phi(k))$, over features $\phi(k)$
that the controller records anyway: the proposer's normalized probability of
the value among the candidates sampled for its slot, the check type, the number
of slots read, the depth of the slot in the read graph, the token length, and
whether the value was proposed before.  The detection rates $\eta_\tau$ are one
parameter per check type.

\paragraph{Hindsight labels.}
When a logged search ends with an accepted state $\sigma$, every key proposed
during it is labeled in hindsight: $f_k=\mathbb 1[k\notin K(\sigma)]$.  The
labels come from the verifier's acceptance, not from reference answers, and
they are relative to the solution found, which is the fault notion that repair
needs.  For unsolved searches the faults stay latent.

\paragraph{Expectation--maximization.}
\method fits $\theta$ and $\eta$ to the evidence of all logged searches, solved
or not, by expectation--maximization \citep{dempster1977maximum}.  The latent
variables are the faults and, for every failed or passed check and each faulty
key it reads, whether that key was detected.  The E-step computes posterior
fault marginals and expected detection counts with the inference of
Section~\ref{sec:evidence}.  The M-step fits $\theta$ by logistic regression on
the fault marginals as soft labels, and sets each $\eta_\tau$ to the expected
number of detections divided by the expected number of faulty keys read by
checks of type $\tau$ (Appendix~\ref{app:learning}).  Passes keep the fit away
from the degenerate solution in which every key is faulty, because each pass
lowers the likelihood of the faulty keys it reads.

\subsection{Fallible Critics}
\label{sec:critics}

Some tasks have no check that certifies a conflict: a final answer that fails a
self-consistency test, or a program that fails a test without localizing the
cause.  \method then uses two kinds of noisy evidence in the same posterior.
A failed final check enters as a \emph{leaky conflict} over the keys $K$ of the
state,
\begin{equation}
  \Pr[\mathsf{fail}\mid f]=
  \begin{cases}
  \mu_1 & \text{if } f_j=1 \text{ for some } j\in K,\\
  \mu_0 & \text{otherwise},
  \end{cases}
  \label{eq:leaky}
\end{equation}
where $\mu_0$ is the rate at which the check rejects a valid state; a certified
check has $\mu_0=0$ and is a clause.  A critic, such as a process reward model
or a self-critique prompt \citep{lightman2024verify,gou2024critic}, then reviews
the decisions of the state and flags suspects.  Each review of decision $j$ is a
sensor with hit rate $\lambda_1=\Pr[\text{flag}\mid f_j=1]$ and false-alarm rate
$\lambda_0=\Pr[\text{flag}\mid f_j=0]$, so it multiplies the odds of $j$ by
$\lambda_1/\lambda_0$ if flagged and by $(1-\lambda_1)/(1-\lambda_0)$ otherwise.
All four rates are learned by the procedure of Section~\ref{sec:learn}.  Leaky
conflicts are never cached as cores, so they never prune a state, and repair
uses the same coverage and cost.  A critic with $\lambda_1=\lambda_0$ carries no
information and leaves the posterior unchanged, so a poor critic is discounted
by its learned rates rather than followed.

\section{Analysis}
\label{sec:analysis}

\paragraph{Inference.}
The first result justifies computing the posterior from the failed checks only.

\begin{proposition}[Posterior]
\label{prop:posterior}
Under the detection model of Equation~\ref{eq:noisyor}, the posterior over faults
given all passed and failed checks and clause cores is
Equation~\ref{eq:posterior}.  Its marginals and every coverage
$\cov(S)$ can be computed exactly in time $O(n\,2^{\omega+1})$, where $n$ is the
number of keys in failed checks and clauses and $\omega$ is the treewidth of the
graph that joins two keys when a failed check or a clause contains both.
Passed checks do not change $\omega$.
\end{proposition}

\noindent
The proof is in Appendix~\ref{app:proofs}.  The read sets of failed checks are
small, since a check reads the slots a step uses, so $\omega$ is small in
practice; Appendix~\ref{app:inference} gives the elimination procedure and the
fallback for large $\omega$.

\paragraph{Admissible repairs.}
A repair that leaves a whole clause core in the state cannot succeed.

\begin{lemma}[Admissibility]
\label{lem:admissible}
If a clause core $C\in\mathcal C$ is contained in $K(s\setminus\dep_s(S))$, then
$\cov(S)=0$, and every extension of the repaired state contains a cached core.
\end{lemma}

\noindent\textit{Proof.}
Every member of $C$ is a suspect outside $\dep_s(S)$, so coverage requires all of
them to be correct, which the clause $\bigvee_{j\in C}f_j$ excludes.  The second
claim holds because $C$ is cached and remains in the state.\hfill$\square$

\paragraph{Guarantees for any admissible rule.}
The repair rule affects only cost, not correctness.

\begin{theorem}[Safety, termination, completeness]
\label{thm:safe}
Assume locality, a verifier that never fails a decision of a valid complete
state, an exact $\accept$, finite slots and domains, a proposer that eventually
proposes every untried value of a slot it is asked about, and no budget limit.
Then for every rule that chooses admissible repairs, including the empty repair
when it is admissible, the search never prunes a valid complete state,
terminates, and returns a valid complete state if and only if one exists.
\end{theorem}

\noindent\textit{Proof sketch.}
Cached cores are sound, so pruning never excludes a valid state.  The state is
always free of cached cores: candidate states are checked against the cache,
retraction only removes keys, and admissibility removes a member of every new
clause core contained in the state.  Each failure therefore yields a core that
contains no cached core and so differs from every cached one, and there are
finitely many sets of keys.  Between failures, each pass assigns one more slot.
The search stops only with an accepted state or an empty exhaustion core, which
is sound only when no valid state exists.  Appendix~\ref{app:proofs} gives the
full proof.\hfill$\square$

\paragraph{The order of repairs.}
When repairs cover disjoint fault patterns, the ratio rule is optimal, as in
satisficing search \citep{simon1975optimal}.

\begin{proposition}[Repair order]
\label{prop:order}
Let $S_1,\dots,S_m$ be candidate repairs whose coverage events are pairwise
disjoint and together certain.  If an attempt with $S_i$ costs $c(S_i)$ and
succeeds exactly when its coverage event holds, then trying repairs in
increasing order of $c(S_i)/\cov(S_i)$ until one succeeds minimizes the
expected total cost.  Choosing the smallest ratio afresh after each failed
attempt, with the posterior conditioned on that failure, gives the same order.
\end{proposition}

\noindent
Disjointness holds, for example, when exactly one suspect is faulty and each
repair retracts one suspect whose closure contains no other suspect; the rule
then ranks suspects by discarded work over fault probability.  With several
faults, coverage events overlap, because a larger closure covers every fault
pattern that a smaller one covers.  The rule is then a greedy choice, and the
experiments measure how close it comes to the oracle repair.

\paragraph{Learning.}
The last result concerns the procedure of Section~\ref{sec:learn}.

\begin{proposition}[Monotone learning]
\label{prop:em}
Each iteration of the procedure in Section~\ref{sec:learn} does not decrease
the log-likelihood $\sum_i\log\Pr[E_i;\theta,\eta]$ of the logged evidence,
including hindsight labels for solved searches.
\end{proposition}

\noindent
The M-step for $\eta$ is in closed form and the M-step for $\theta$ is a concave
maximization, so the iteration is an exact EM step and the classical
monotonicity argument applies (Appendix~\ref{app:proofs}).

\section{Experiments}
\label{sec:experiments}

The experiments test whether diagnosing all evidence improves repair over rules
that decide from one conflict, under the same budget.

\subsection{Setup}
\label{sec:setup}

\paragraph{Tasks.}
Three tasks have certified checks.  \emph{GSM8K-Struct-500} poses GSM8K problems
\citep{cobbe2021gsm8k} with quantity slots, checked by exact arithmetic.
\emph{ProofWriter-600} has 100 problems at each depth from 0 to 5
\citep{tafjord2021proofwriter}, checked by a rule engine.
\emph{Blocksworld-500} has PlanBench problems \citep{valmeekam2023planbench} with
plans of depth 3 to 7, checked by a simulator.  Two tasks have no certified
checks.  On \emph{MATH-500} \citep{lightman2024verify}, a final critic judges
the answer and its failure enters as a leaky conflict.  On \emph{HumanEval-164}
\citep{chen2021codex}, search uses generated tests and a process critic, and the
official tests are used only for evaluation.  We report accuracy, and pass@1 on
HumanEval.

\paragraph{Models and budget.}
The proposer is Qwen2.5-7B-Instruct and the critic Qwen2.5-14B-Instruct
\citep{yang2024qwen25}.  Each problem has a budget of 32K 7B-equivalent tokens,
$T_{\mathrm{eq}}=T_{\mathrm{proposer}}+2T_{\mathrm{critic}}$, which counts the
critic's input and output tokens twice; a cached prefix is counted only when its
KV cache is first computed, and the arithmetic checker, rule engine, and
simulator consume no LLM tokens.  \method considers repairs of up to $r=3$ suspects and
runs exact variable elimination up to induced width 12, beyond which it draws
20K Gibbs samples.  Fault priors, detection rates, and critic rates are learned
by EM on 10K search logs from a development split disjoint from the test
problems.  Metrics are computed per task and macro-averaged, over three seeds
that keep problems and decisions paired.

\paragraph{Methods.}
All methods share the proposer, checks, critics, core cache, candidate
ordering, and budget, and differ only in the repair rule.
\emph{Chronological retreat} retracts the latest accepted step.
\emph{Conflict backjumping} resamples the rejected step until its slot is
exhausted and then returns to the latest member of the conflict
\citep{prosser1993hybrid}.  \emph{Latest-conflict confidence} retracts the
accepted member of the newest conflict with the smallest ratio of discarded
tokens to fault probability, as in the per-conflict rule of
Figure~\ref{fig:overview}.  \emph{Single-fault Bayesian repair} uses all pass, fail, and critic
evidence and the learned parameters of \method, but restricts the posterior to
at most one faulty accepted suspect and the repair to the empty repair or one
step.  The \emph{oracle repair} uses hindsight fault labels and chooses the
cheapest repair that removes every actual fault; it cannot be deployed and
bounds what better diagnosis can gain.

\begin{table*}[t]
\centering
\small
\setlength{\tabcolsep}{4pt}
\begin{tabular}{@{}lcccccccc@{}}
\toprule
& \multicolumn{6}{c}{Accuracy (\%)} & \multicolumn{2}{c}{Cost per problem} \\
\cmidrule(lr){2-7}\cmidrule(l){8-9}
Method & GSM8K & ProofWriter & Blocksworld & MATH & HumanEval & Average & Eq.\ tokens & Checks \\
\midrule
Chronological retreat & 82.4 & 91.8 & 84.2 & 67.8 & 65.9 & 78.4 & 18.2K & 31.4 \\
Conflict backjumping & 84.0 & 93.2 & 86.0 & 68.6 & 66.5 & 79.7 & 14.7K & 26.1 \\
Latest-conflict confidence & 84.6 & 93.7 & 86.8 & 69.0 & 67.1 & 80.2 & 13.9K & 24.7 \\
Single-fault Bayesian repair & 85.1 & 94.0 & 87.2 & 69.4 & 67.5 & 80.6 & 13.3K & 23.5 \\
\method & \textbf{86.2} & \textbf{94.8} & \textbf{88.6} & \textbf{70.2} & \textbf{68.3} & \textbf{81.6} & \textbf{12.4K} & \textbf{21.8} \\
\midrule
Oracle repair & 87.4 & 95.5 & 89.8 & 71.1 & 69.5 & 82.7 & 11.3K & 19.9 \\
\bottomrule
\end{tabular}
\caption{Main results with Qwen2.5-7B-Instruct under a budget of 32K
7B-equivalent tokens per problem, averaged over three seeds.  HumanEval reports
pass@1 on the official tests.  Cost columns give 7B-equivalent generated tokens
and checks per problem.  The oracle repair uses hindsight fault labels; bold
marks the best non-oracle method.}
\label{tab:main}
\end{table*}

\subsection{Main Results}
\label{sec:main}

\method is the most accurate non-oracle method on every task
(Table~\ref{tab:main}).  Its average accuracy is 81.6\%, 1.0 point above
single-fault Bayesian repair and 1.4 points above the latest-conflict rule, and
it uses 6.8\% and 10.8\% fewer equivalent tokens and 7.2\% and 11.7\% fewer
checks than these two baselines.  The gains are similar on tasks with and
without certified checks: 0.8 to 1.4 points over single-fault Bayesian repair
on the three certified tasks and 0.8 on each of MATH and HumanEval.  The
oracle repair is 1.1 points higher and uses 1.1K fewer tokens, which bounds what
better diagnosis can still add.

\subsection{Multiple Faults}
\label{sec:multi}

\begin{table}[t]
\centering
\small
\setlength{\tabcolsep}{3pt}
\begin{tabular}{@{}lccc@{}}
\toprule
Repair policy & Removes all & Discard & Repeat \\
\midrule
Chronological & 35\% & 148 & 3.8 \\
Conflict backjump & 48\% & 126 & 3.1 \\
Latest-conflict confidence & 54\% & 111 & 2.7 \\
Single-fault posterior & 61\% & 103 & 2.4 \\
\method & \textbf{78\%} & \textbf{96} & \textbf{1.5} \\
\midrule
Oracle & 100\% & 82 & 1.0 \\
\bottomrule
\end{tabular}
\caption{The first repair of each failed trace: share of repairs that remove
every faulty accepted step, generated tokens discarded per repair, and repeated
failures: failed checks attributable to a fault present at that repair,
including the one that triggered it, until all such faults are removed or search
ends.  The oracle removes them all at once, so its value is 1.0.}
\label{tab:repair}
\end{table}

At the first repair of a failed trace, 24\% of traces have no faulty accepted
step, so the rejected candidate is the only fault, 43\% have one, 23\% have two,
and 10\% have three or more (Figure~\ref{fig:diagnosis}a).  A third of the
traces therefore need a repair of several steps, and a rule that retracts one
step can remove every fault in at most 67\% of first repairs.
\method removes every fault in 78\% of them, above that bound, against 61\% for
the single-fault posterior and 54\% for the latest-conflict rule
(Table~\ref{tab:repair}).  It also discards the fewest tokens per repair among
the deployable policies, 96, and the failures that the same faults cause again fall from 2.7 per trace with
the latest-conflict rule to 1.5.  The
sizes of its repairs follow the distribution of faults: \method chooses the
empty repair in 18\% of first repairs, one step in 54\%, two in 23\%, and three
in 5\%, half the share of traces with three or more faults.

Accuracy follows the same pattern (Figure~\ref{fig:diagnosis}b).  Half of the
test traces reach a first repair, and all methods coincide on the other half,
which succeeds 94.0\% of the time: nearly always on the certified tasks, whose
acceptance is exact, and about 85\% of the time on MATH and HumanEval.  Repaired
traces succeed less often because hard ones exhaust the budget before reaching
an accepted state.  Among them, \method raises the success rate from 67.2\% for
single-fault Bayesian repair to 69.2\%, and the gain grows with the number of
faulty accepted steps at the first repair: 0.4 points with none, 0.8 with one,
4.2 with two, 62.0\% against 57.8\%, and 6.0 with three or more, 50.0\% against
44.0\%.  These are conditional success rates; weighted by the share of repaired
traces, they give the differences of Table~\ref{tab:main}.  The oracle's
remaining advantage is also largest with several faults, 4.3 and 5.0 points.

\subsection{Quality of Fault Estimates}
\label{sec:calibration}

\begin{figure*}[t]
\centering
\includegraphics[width=\textwidth]{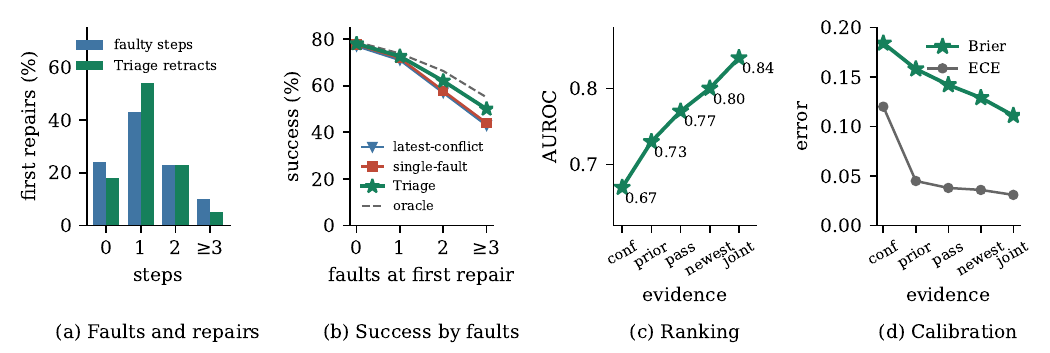}
\caption{(a)~Number of faulty accepted steps at the first repair of a failed
trace, and number of steps \method retracts there.  (b)~Final success rate of
traces with at least one repair, half of all traces, by the number of faulty
accepted steps at the first repair.  (c, d)~Fault estimates for accepted suspects against hindsight
labels as evidence is added cumulatively: the proposer's calibrated confidence,
the learned prior, passed checks, the newest failed check, and the joint
posterior over all evidence.
Appendix~\ref{app:results} lists the values.}
\label{fig:diagnosis}
\end{figure*}

We evaluate fault estimates on the accepted suspects of repair events in solved
traces, whose final accepted state gives hindsight labels; each decision is
counted once, when it first becomes a suspect, and unsolved traces enter only
EM training.  Each source of evidence improves the estimates
(Figure~\ref{fig:diagnosis}c,d).  The proposer's confidence ranks faulty steps
with an AUROC of 0.67 and is poorly calibrated, with an ECE of 0.120.  The
learned prior raises AUROC to 0.73 and lowers ECE to 0.045, passed checks raise
AUROC to 0.77, and the newest failed check to 0.80.  The joint posterior over
all evidence reaches 0.84, with a Brier score of 0.111 against 0.184 for the
confidence and an ECE of 0.031.  The gain from the newest failed check to the
joint posterior, 0.04 AUROC, is the information that rules deciding from one
conflict leave unused.

\begin{table}[t]
\centering
\small
\setlength{\tabcolsep}{4pt}
\begin{tabular}{@{}llc@{}}
\toprule
Task & Rate & Value \\
\midrule
GSM8K-Struct & $\eta$, exact arithmetic & 0.91 \\
ProofWriter & $\eta$, rule engine & 0.96 \\
Blocksworld & $\eta$, simulator & 0.94 \\
All certified & exhaustion clause & 1.00 \\
\midrule
MATH & critic $\lambda_1$ / $\lambda_0$ & 0.69 / 0.21 \\
& final check $\mu_1$ / $\mu_0$ & 0.88 / 0.07 \\
HumanEval & critic $\lambda_1$ / $\lambda_0$ & 0.74 / 0.16 \\
& final check $\mu_1$ / $\mu_0$ & 0.91 / 0.04 \\
\bottomrule
\end{tabular}
\caption{Learned rates.  $\eta$: detection rate of a faulty key read by a
certified check (clauses are deterministic).  $\lambda_1,\lambda_0$: critic
flags on faulty and correct decisions.  $\mu_1,\mu_0$: rejection of invalid and
valid states by the final check.}
\label{tab:rates}
\end{table}

The learned detection rates of the certified checks are 0.91 to 0.96
(Table~\ref{tab:rates}).  A check therefore misses up to one faulty key in
eleven, and a pass multiplies the odds of each key it reads by 0.04 to 0.09
rather than clearing it, which is why pass evidence is weighted rather than
trusted.

\subsection{Tasks without Certified Checks}
\label{sec:soft-results}

On MATH and HumanEval, the critic flags a faulty decision 69\% and 74\% of the
time and a correct one 21\% and 16\% of the time (Table~\ref{tab:rates}), so a
flag multiplies the odds of a decision by 3.3 and 4.6.  The final checks reject
invalid states 88\% and 91\% of the time and valid states 7\% and 4\% of the
time.  These signals change only the repair posterior; they are never cached
as cores and never prune a state.  With them, \method improves on single-fault
Bayesian repair by 0.8 points on each task (Table~\ref{tab:main}).

\subsection{Ablations}
\label{sec:ablation}

Table~\ref{tab:ablation} removes one component at a time.  Restricting the
posterior to the newest failed check, while keeping the search over empty and
multi-step repairs, costs the most, 1.1 points and 1.2K tokens, and lowers the
share of first repairs that remove every fault from 78\% to 66\%.  It still
removes more faults than single-fault Bayesian repair, 66\% against 61\%, which
uses all evidence but one-step repairs, and the two reach similar accuracy,
80.5\% and 80.6\%: both joint evidence and multi-step repairs are needed.
Allowing only single-step repairs costs 0.9 points, and its 64\% stays below
the 67\% bound for such repairs.  Uniform fault priors cost 0.8 points, and
removing the empty repair 0.7, because \method then retracts accepted steps when
the rejected candidate is the only fault.  Dropping pass evidence costs 0.6
points, and fixing the detection rate at 0.7 instead of learning it 0.5.
Ignoring the dependent work in the cost leaves fault removal almost unchanged,
77\%, but uses the most tokens of any variant, 14.1K, so the cost term saves
computation rather than finding faults.

\section{Related Work}
\label{sec:related}

\paragraph{Test-time search for reasoning.}
Chain-of-thought prompting and self-consistency sample and vote over complete
traces \citep{wei2022chain,wang2023self}, and Tree of Thoughts, Graph of
Thoughts, RAP, and LATS search over partial reasoning states
\citep{yao2023tree,besta2024graph,hao2023rap,zhou2024lats}.  MLR separates plan
descriptors from step execution \citep{xiong2026enhancing}, and DeepControl
adapts how much retrieved information enters search-augmented reasoning
\citep{xiong2026adaptive}.  Self-backtracking trains a model to decide when to
backtrack \citep{yang2025selfbacktracking}, and LLM--solver pipelines backtrack
chronologically over constraint violations \citep{stechly2025backtracking}.
These methods decide where search goes next; \method decides which accepted
steps a set of failures implicates.

\begin{table}[t]
\centering
\small
\setlength{\tabcolsep}{3pt}
\begin{tabular}{@{}lcccc@{}}
\toprule
Variant & Avg. & Tokens & Removes & Repeat \\
\midrule
\method & \textbf{81.6} & \textbf{12.4K} & \textbf{78\%} & \textbf{1.5} \\
No pass evidence & 81.0 & 12.9K & 74\% & 1.9 \\
Newest conflict only & 80.5 & 13.6K & 66\% & 2.2 \\
No empty repair & 80.9 & 13.1K & 72\% & 2.1 \\
Single-step repairs only & 80.7 & 13.4K & 64\% & 2.3 \\
Uniform fault priors & 80.8 & 13.2K & 68\% & 2.2 \\
Ignore dependent cost & 80.9 & 14.1K & 77\% & 1.6 \\
Fixed $\eta=0.7$ & 81.1 & 12.8K & 73\% & 1.9 \\
\bottomrule
\end{tabular}
\caption{Ablations: average accuracy over the five tasks, equivalent tokens per
problem, share of first repairs that remove every fault, and repeated failures
per trace.}
\label{tab:ablation}
\end{table}

\paragraph{Verification and refinement.}
Process reward models score intermediate steps
\citep{uesato2022solving,lightman2024verify}, ProcessBench evaluates whether they
locate the first error \citep{zheng2025processbench}, and Self-Refine,
Reflexion, and CRITIC revise answers from feedback
\citep{madaan2023selfrefine,shinn2023reflexion,gou2024critic}.  SWAP verifies
steps against an entailment-graph world model \citep{xiong2025deliberate}, and
LLM-Modulo frameworks pair generation with sound external checkers
\citep{kambhampati2024llmmodulo}.  QXR repairs an inconsistent set of
natural-language claims by finding minimal conflicting subsets and deleting a
small hitting set of claims \citep{he2026global}.  \method uses such signals as
evidence in one posterior, weighs a repair against the dependent steps it
discards, and repairs during search rather than after it.

\paragraph{Diagnosis.}
Model-based diagnosis characterizes the diagnoses of a system as the minimal
hitting sets of its conflicts \citep{reiter1987theory,greiner1989correction},
and GDE ranks them by probability and chooses measurements
\citep{dekleer1987diagnosing,dekleer1989behavioral}.  Noisy-OR networks make
negative findings cheap to absorb \citep{heckerman1989tractable}, and
spectrum-based fault localization combines hitting sets with Bayesian ranking
of program components \citep{abreu2009spectrum}.  \method adapts these ideas to
a search that creates its components as it goes: repairs are costed by the
dependent work they discard, the rejected step competes with the steps it read,
and fault priors are learned from the search's own logs.

\paragraph{Backtracking in classical search.}
Dependency-directed backtracking and truth maintenance retract only what
depends on a contradiction \citep{stallman1977forward,doyle1979tms}.
Conflict-directed backjumping and clause learning return to the latest
implicated decision and cache explanations
\citep{prosser1993hybrid,dechter1990enhancement,silva1999grasp}, and dynamic
backtracking erases a culprit while keeping later assignments
\citep{ginsberg1993dynamic}.  \method keeps their caches and retraction and
replaces the choice of culprit with diagnosis.

\section{Conclusion}
\label{sec:conclusion}

A failed check implicates the steps it read, but which of them to revise
depends on every other check, failed or passed.  \method treats repair of
language-model reasoning as multiple-fault diagnosis: a noisy-OR model turns
checks into a posterior over faulty steps that depends on the failed checks
alone, repairs are chosen by discarded work over the probability of removing
every fault, and the estimates are learned from search logs without step
labels.  The guarantees of conflict-directed search hold for every admissible
repair, and fallible critics enter the same posterior with learned
reliability.  On five tasks, \method improves average accuracy by 1.0 point over
single-fault Bayesian repair with 6.8\% fewer equivalent tokens, and its first
repair removes every fault in 78\% of failed traces, against 61\%.

\section*{Limitations}

\method relies on a locality contract and on declared reads, which tasks with
equations, rule engines, simulators, or tests expose, and other tasks may not.
Its fault model treats keys as independent and detections as independent given
the faults, so errors that share one cause are represented only through the read
structure.  The ratio rule is optimal only when repairs cover disjoint fault
patterns; the oracle repair is 1.1 points more accurate, so better diagnosis
remains the main lever.  Fault estimates are learned from 10K development logs of
the same task family, and on tasks without certified checks the critic's
false-alarm rate of 0.16 to 0.21 bounds how sharply a flag can localize a fault.

\bibliography{refs}

@inproceedings{wei2022chain,
  title={Chain-of-Thought Prompting Elicits Reasoning in Large Language Models},
  author={Wei, Jason and Wang, Xuezhi and Schuurmans, Dale and Bosma, Maarten and Xia, Fei and Chi, Ed and Le, Quoc V. and Zhou, Denny},
  booktitle={Advances in Neural Information Processing Systems},
  volume={35},
  pages={24824--24837},
  year={2022}
}

@inproceedings{wang2023self,
  title={Self-Consistency Improves Chain of Thought Reasoning in Language Models},
  author={Wang, Xuezhi and Wei, Jason and Schuurmans, Dale and Le, Quoc V. and Chi, Ed H. and Narang, Sharan and Chowdhery, Aakanksha and Zhou, Denny},
  booktitle={International Conference on Learning Representations},
  year={2023}
}

@inproceedings{yao2023tree,
  title={Tree of Thoughts: Deliberate Problem Solving with Large Language Models},
  author={Yao, Shunyu and Yu, Dian and Zhao, Jeffrey and Shafran, Izhak and Griffiths, Thomas L. and Cao, Yuan and Narasimhan, Karthik},
  booktitle={Advances in Neural Information Processing Systems},
  volume={36},
  pages={11809--11822},
  year={2023}
}

@inproceedings{madaan2023selfrefine,
  title={Self-Refine: Iterative Refinement with Self-Feedback},
  author={Madaan, Aman and Tandon, Niket and Gupta, Prakhar and Hallinan, Skyler and Gao, Luyu and Wiegreffe, Sarah and Alon, Uri and Dziri, Nouha and Prabhumoye, Shrimai and Yang, Yiming and others},
  booktitle={Advances in Neural Information Processing Systems},
  volume={36},
  pages={46534--46594},
  year={2023}
}

@inproceedings{shinn2023reflexion,
  title={Reflexion: Language Agents with Verbal Reinforcement Learning},
  author={Shinn, Noah and Cassano, Federico and Gopinath, Ashwin and Narasimhan, Karthik and Yao, Shunyu},
  booktitle={Advances in Neural Information Processing Systems},
  volume={36},
  pages={8634--8652},
  year={2023}
}

@inproceedings{lightman2024verify,
  title={Let's Verify Step by Step},
  author={Lightman, Hunter and Kosaraju, Vineet and Burda, Yura and Edwards, Harrison and Baker, Bowen and Lee, Teddy and Leike, Jan and Schulman, John and Sutskever, Ilya and Cobbe, Karl},
  booktitle={International Conference on Learning Representations},
  year={2024}
}

@inproceedings{besta2024graph,
  title={Graph of Thoughts: Solving Elaborate Problems with Large Language Models},
  author={Besta, Maciej and Blach, Nils and Kubicek, Ales and Gerstenberger, Robert and Podstawski, Michal and Gianinazzi, Lukas and Gajda, Joanna and Lehmann, Tomasz and Niewiadomski, Hubert and Nyczyk, Piotr and Hoefler, Torsten},
  booktitle={Proceedings of the AAAI Conference on Artificial Intelligence},
  volume={38},
  pages={17682--17690},
  year={2024}
}

@article{kambhampati2024llmmodulo,
  title={{LLM}s Can't Plan, But Can Help Planning in {LLM}-Modulo Frameworks},
  author={Kambhampati, Subbarao and Valmeekam, Karthik and Guan, Lin and Stechly, Kino and Verma, Mudit and Bhambri, Siddhant and Saldyt, Lucas},
  journal={arXiv preprint arXiv:2402.01817},
  year={2024}
}

@inproceedings{stechly2025backtracking,
  title={An {LLM}-Solver Collaboration Framework for Multi-Constraint Planning},
  author={Stechly, Kino and Marquez, Matthew and Kambhampati, Subbarao},
  booktitle={International Conference on Learning Representations},
  year={2025}
}

@article{dechter1990enhancement,
  title={Enhancement Schemes for Constraint Processing: Backjumping, Learning, and Cutset Decomposition},
  author={Dechter, Rina},
  journal={Artificial Intelligence},
  volume={41},
  number={3},
  pages={273--312},
  year={1990},
  publisher={Elsevier}
}

@article{prosser1993hybrid,
  title={Hybrid Algorithms for the Constraint Satisfaction Problem},
  author={Prosser, Patrick},
  journal={Computational Intelligence},
  volume={9},
  number={3},
  pages={268--299},
  year={1993}
}

@article{silva1999grasp,
  title={{GRASP}: A Search Algorithm for Propositional Satisfiability},
  author={Marques-Silva, Jo{\~a}o P. and Sakallah, Karem A.},
  journal={IEEE Transactions on Computers},
  volume={48},
  number={5},
  pages={506--521},
  year={1999}
}

@inproceedings{hao2023rap,
  title={Reasoning with Language Model is Planning with World Model},
  author={Hao, Shibo and Gu, Yi and Ma, Haodi and Hong, Joshua and Wang, Zhen and Wang, Daisy and Hu, Zhiting},
  booktitle={Proceedings of the 2023 Conference on Empirical Methods in Natural Language Processing},
  pages={8154--8173},
  year={2023},
  publisher={Association for Computational Linguistics},
  doi={10.18653/v1/2023.emnlp-main.507}
}

@inproceedings{zhou2024lats,
  title={Language Agent Tree Search Unifies Reasoning, Acting, and Planning in Language Models},
  author={Zhou, Andy and Yan, Kai and Shlapentokh-Rothman, Michal and Wang, Haohan and Wang, Yu-Xiong},
  booktitle={Proceedings of the 41st International Conference on Machine Learning},
  volume={235},
  pages={62138--62160},
  year={2024},
  publisher={PMLR}
}

@inproceedings{gou2024critic,
  title={{CRITIC}: Large Language Models Can Self-Correct with Tool-Interactive Critiquing},
  author={Gou, Zhibin and Shao, Zhihong and Gong, Yeyun and Shen, Yelong and Yang, Yujiu and Duan, Nan and Chen, Weizhu},
  booktitle={International Conference on Learning Representations},
  year={2024}
}

@inproceedings{zheng2025processbench,
  title={{ProcessBench}: Identifying Process Errors in Mathematical Reasoning},
  author={Zheng, Chujie and Zhang, Zhenru and Zhang, Beichen and Lin, Runji and Lu, Keming and Yu, Bowen and Liu, Dayiheng and Zhou, Jingren and Lin, Junyang},
  booktitle={Proceedings of the 63rd Annual Meeting of the Association for Computational Linguistics (Volume 1: Long Papers)},
  pages={1009--1024},
  year={2025},
  publisher={Association for Computational Linguistics},
  doi={10.18653/v1/2025.acl-long.50}
}

@article{uesato2022solving,
  title={Solving Math Word Problems with Process- and Outcome-Based Feedback},
  author={Uesato, Jonathan and Kushman, Nate and Kumar, Ramana and Song, Francis and Siegel, Noah and Wang, Lisa and Creswell, Antonia and Irving, Geoffrey and Higgins, Irina},
  journal={arXiv preprint arXiv:2211.14275},
  year={2022}
}

@article{stallman1977forward,
  title   = {Forward Reasoning and Dependency-Directed Backtracking in a System for Computer-Aided Circuit Analysis},
  author  = {Stallman, Richard M. and Sussman, Gerald J.},
  journal = {Artificial Intelligence},
  volume  = {9},
  number  = {2},
  pages   = {135--196},
  year    = {1977}
}

@article{doyle1979tms,
  title   = {A Truth Maintenance System},
  author  = {Doyle, Jon},
  journal = {Artificial Intelligence},
  volume  = {12},
  number  = {3},
  pages   = {231--272},
  year    = {1979}
}

@article{ginsberg1993dynamic,
  title   = {Dynamic Backtracking},
  author  = {Ginsberg, Matthew L.},
  journal = {Journal of Artificial Intelligence Research},
  volume  = {1},
  pages   = {25--46},
  year    = {1993}
}

@article{simon1975optimal,
  title   = {Optimal Problem-Solving Search: All-or-None Solutions},
  author  = {Simon, Herbert A. and Kadane, Joseph B.},
  journal = {Artificial Intelligence},
  volume  = {6},
  number  = {3},
  pages   = {235--247},
  year    = {1975}
}

@article{yang2025selfbacktracking,
  title   = {Step Back to Leap Forward: Self-Backtracking for Boosting Reasoning of Language Models},
  author  = {Yang, Xiao-Wen and Zhu, Xuan-Yi and Wei, Wen-Da and Zhang, Ding-Chu and Shao, Jie-Jing and Zhou, Zhi and Guo, Lan-Zhe and Li, Yu-Feng},
  journal = {arXiv preprint arXiv:2502.04404},
  year    = {2025}
}

@inproceedings{xiong2026enhancing,
  title={Enhancing language model reasoning with structured multi-level modeling},
  author={Xiong, Siheng and Payani, Ali and Fekri, Faramarz},
  booktitle={International Conference on Learning Representations},
  volume={2026},
  pages={36557--36610},
  year={2026}
}

@article{dekleer1987diagnosing,
  title   = {Diagnosing Multiple Faults},
  author  = {de Kleer, Johan and Williams, Brian C.},
  journal = {Artificial Intelligence},
  volume  = {32},
  number  = {1},
  pages   = {97--130},
  year    = {1987}
}

@article{reiter1987theory,
  title   = {A Theory of Diagnosis from First Principles},
  author  = {Reiter, Raymond},
  journal = {Artificial Intelligence},
  volume  = {32},
  number  = {1},
  pages   = {57--95},
  year    = {1987}
}

@article{greiner1989correction,
  title   = {A Correction to the Algorithm in {Reiter}'s Theory of Diagnosis},
  author  = {Greiner, Russell and Smith, Barbara A. and Wilkerson, Ralph W.},
  journal = {Artificial Intelligence},
  volume  = {41},
  number  = {1},
  pages   = {79--88},
  year    = {1989}
}

@inproceedings{xiong2026adaptive,
  title={Adaptive information control for search-augmented LLM reasoning},
  author={Xiong, Siheng and Gungordu, Oguzhan and Johnson, Blair and Kerce, James Clayton and Fekri, Faramarz},
  booktitle={Findings of the Association for Computational Linguistics: EMNLP 2026},
  pages={1036--1078},
  year={2026}
}

@inproceedings{dekleer1989behavioral,
  title     = {Diagnosis with Behavioral Modes},
  author    = {de Kleer, Johan and Williams, Brian C.},
  booktitle = {Proceedings of the Eleventh International Joint Conference on Artificial Intelligence},
  pages     = {1324--1330},
  year      = {1989}
}

@inproceedings{abreu2009spectrum,
  title     = {Spectrum-Based Multiple Fault Localization},
  author    = {Abreu, Rui and Zoeteweij, Peter and van Gemund, Arjan J. C.},
  booktitle = {Proceedings of the 24th IEEE/ACM International Conference on Automated Software Engineering},
  pages     = {88--99},
  year      = {2009}
}

@article{dempster1977maximum,
  title   = {Maximum Likelihood from Incomplete Data via the {EM} Algorithm},
  author  = {Dempster, Arthur P. and Laird, Nan M. and Rubin, Donald B.},
  journal = {Journal of the Royal Statistical Society: Series B},
  volume  = {39},
  number  = {1},
  pages   = {1--38},
  year    = {1977}
}

@article{lauritzen1988local,
  title   = {Local Computations with Probabilities on Graphical Structures and Their Application to Expert Systems},
  author  = {Lauritzen, Steffen L. and Spiegelhalter, David J.},
  journal = {Journal of the Royal Statistical Society: Series B},
  volume  = {50},
  number  = {2},
  pages   = {157--224},
  year    = {1988}
}

@inproceedings{he2026global,
  title     = {Global Consistency Repair for Natural-Language Claim Sets},
  author    = {He, Paul and Kirschbaum, Elke and Kasiviswanathan, Shiva},
  booktitle = {Proceedings of the 2026 Conference on Empirical Methods in Natural Language Processing},
  year      = {2026}
}

@inproceedings{heckerman1989tractable,
  title     = {A Tractable Inference Algorithm for Diagnosing Multiple Diseases},
  author    = {Heckerman, David},
  booktitle = {Proceedings of the Fifth Conference on Uncertainty in Artificial Intelligence},
  pages     = {163--171},
  year      = {1989}
}

@article{cobbe2021gsm8k,
  title={Training Verifiers to Solve Math Word Problems},
  author={Cobbe, Karl and Kosaraju, Vineet and Bavarian, Mohammad and Chen, Mark and Jun, Heewoo and Kaiser, Lukasz and Plappert, Matthias and Tworek, Jerry and Hilton, Jacob and Nakano, Reiichiro and Hesse, Christopher and Schulman, John},
  journal={arXiv preprint arXiv:2110.14168},
  year={2021}
}

@inproceedings{valmeekam2023planbench,
  title={{PlanBench}: An Extensible Benchmark for Evaluating Large Language Models on Planning and Reasoning about Change},
  author={Valmeekam, Karthik and Marquez, Matthew and Olmo, Alberto and Sreedharan, Sarath and Kambhampati, Subbarao},
  booktitle={Advances in Neural Information Processing Systems},
  volume={36},
  pages={38975--38987},
  year={2023}
}

@article{chen2021codex,
  title={Evaluating Large Language Models Trained on Code},
  author={Chen, Mark and Tworek, Jerry and Jun, Heewoo and others},
  journal={arXiv preprint arXiv:2107.03374},
  year={2021}
}

@article{yang2024qwen25,
  title = {{Qwen2.5} Technical Report},
  author = {{Qwen Team} and Yang, An and Yang, Baosong and others},
  journal = {arXiv preprint arXiv:2412.15115},
  year = {2024}
}

@inproceedings{tafjord2021proofwriter,
  title     = {{ProofWriter}: Generating Implications, Proofs, and Abductive Statements over Natural Language},
  author    = {Tafjord, Oyvind and Dalvi Mishra, Bhavana and Clark, Peter},
  booktitle = {Findings of the Association for Computational Linguistics: ACL-IJCNLP 2021},
  pages     = {3621--3634},
  year      = {2021}
}

@inproceedings{xiong2025deliberate,
  title={Deliberate reasoning in language models as structure-aware planning with an accurate world model},
  author={Xiong, Siheng and Payani, Ali and Yang, Yuan and Fekri, Faramarz},
  booktitle={Proceedings of the 63rd Annual Meeting of the Association for Computational Linguistics (Volume 1: Long Papers)},
  pages={31900--31931},
  year={2025}
}

\newpage
\appendix

\section{Inference and Enumeration}
\label{app:inference}

\paragraph{Graphical model.}
The variables are the keys that appear in a failed check or a clause core.  Each
variable has the unary factor $(1,\tilde o_j)$ of Equation~\ref{eq:odds}, each
failed check $a$ has the factor
$1-\prod_{j\in A_a}(1-\eta_{\tau(a)})^{f_j}$ on its read set, each clause the
indicator of $\bigvee_{j\in C}f_j$, each leaky conflict the factor of
Equation~\ref{eq:leaky}, and each critic review a unary factor.  A noisy-OR or clause factor depends on its variables
only through the number of faulty ones, so it is stored as a vector of length
$|A_a|+1$ rather than a table.

\paragraph{Elimination.}
\method orders variables by the min-fill heuristic and runs variable elimination
for the normalizing constant $Z$.  The coverage of Equation~\ref{eq:coverage} is
$Z_S/Z$, where $Z_S$ is the same sum with the variables of
$M\setminus\dep_s(S)$ clamped to zero; clamping only removes variables, so the
same order applies.  Fault marginals are obtained in one backward pass, as in
the junction-tree algorithm \citep{lauritzen1988local}.

\paragraph{Fallback.}
If the induced width of the order exceeds a cap, \method estimates the
posterior by Gibbs sampling over the coupled variables and reports the same
quantities from the samples.  The cap and the number of samples are recorded
with the configuration.

\paragraph{Repairs.}
Repairs are enumerated by size up to $r$.  Two repairs with the same closure are
merged, and a repair whose closure is a superset of another's with no smaller
ratio is skipped once both are evaluated.  Admissibility is checked by testing
whether the closure meets every clause core in the state.

\section{Worked Example}
\label{app:example}

This appendix recomputes Figure~\ref{fig:overview}.  Six decisions have been
accepted, with the token counts, reads, and fault probabilities after their
passed checks below.

\begin{center}
\small
\begin{tabular}{@{}lcccccc@{}}
\toprule
Decision & $d_1$ & $d_2$ & $d_3$ & $d_4$ & $d_5$ & $d_6$ \\
\midrule
Tokens & 40 & 30 & 50 & 60 & 45 & 35 \\
Reads & -- & $d_1$ & $d_1$ & $d_2$ & $d_3$ & $d_4$ \\
$p$ & .05 & .15 & .10 & .10 & .25 & .35 \\
\bottomrule
\end{tabular}
\end{center}

\paragraph{Evidence.}
Two candidates for slot~7 fail their checks, each with prior fault probability
$0.20$ and detection rate $\eta=0.6$.  Candidate $c_7$ read $d_2$ and $d_5$, and
$c_8$ read $d_5$ and $d_6$, so the failed checks have read sets
$A_1=\{c_7,d_2,d_5\}$ and $A_2=\{c_8,d_5,d_6\}$.  The keys of $d_1$, $d_3$, and
$d_4$ appear in no failed check and keep their probabilities.

\paragraph{Posterior.}
For a fault pattern $f$ on $\{c_7,c_8,d_2,d_5,d_6\}$, the unnormalized
posterior is the prior probability of $f$ times
$\prod_{i=1,2}\bigl(1-0.4^{\,n_i(f)}\bigr)$, where $n_i(f)$ is the number of
faulty keys in $A_i$.  For instance, the pattern in which only $d_5$ is faulty
has $n_1=n_2=1$ and weight
$0.25\cdot0.85\cdot0.65\cdot0.8^2\cdot0.6^2=0.0318$.  Summing over the 32
patterns gives $Z=0.1682$.  Grouping patterns by their faulty members among
the suspects $\{d_2,d_5,d_6\}$ gives the probabilities in
Figure~\ref{fig:overview}b: $\{d_5\}$ $0.345$, $\{d_5,d_6\}$ $0.246$, $\{d_6\}$
$0.103$, $\{d_2,d_6\}$ $0.098$, $\{d_2,d_5\}$ $0.081$, $\{d_2,d_5,d_6\}$
$0.058$, none $0.035$, and $\{d_2\}$ $0.034$.  The marginals are $0.270$ for
$d_2$, $0.729$ for $d_5$, and $0.505$ for $d_6$.

\paragraph{Repairs.}
The closures are $\dep(d_5)=\{d_5\}$, $\dep(d_6)=\{d_6\}$, and
$\dep(d_2)=\{d_2,d_4,d_6\}$, since $d_4$ reads $d_2$ and $d_6$ reads $d_4$.  With
$c_0=25$, the candidate repairs are:

\begin{center}
\small
\begin{tabular}{@{}lccc@{}}
\toprule
Retracted & Cost & Coverage & Ratio \\
\midrule
$d_5,d_6$ & 105 & 0.730 & 143.9 \\
$d_5$ & 70 & 0.380 & 184.1 \\
$d_2,d_4,d_5,d_6$ & 195 & 1.000 & 195.0 \\
$d_6$ & 60 & 0.139 & 432.8 \\
$d_2,d_4,d_6$ & 150 & 0.271 & 554.1 \\
nothing & 25 & 0.035 & 704.7 \\
\bottomrule
\end{tabular}
\end{center}

\noindent
The coverage of retracting $d_5$ is the probability that neither $d_2$ nor $d_6$
is faulty, $0.345+0.035=0.380$, and that of retracting $d_5$ and $d_6$ adds the
patterns $\{d_6\}$ and $\{d_5,d_6\}$, giving $0.730$.  The repairs $\{d_2,d_5\}$
and $\{d_2,d_5,d_6\}$ have the same closure, as do $\{d_2\}$ and $\{d_2,d_6\}$,
and are merged.  \method retracts $d_5$ and $d_6$ and keeps $d_1$, $d_2$, $d_3$,
and $d_4$ with their verdicts.

\paragraph{Per-conflict rule.}
A rule that sees only the latest conflict $A_2$ and normalizes the fault
probabilities of its accepted members gives $0.25/0.60=0.42$ to $d_5$ and
$0.58$ to $d_6$, and ranks them by discarded tokens over this probability:
$45/0.42=108$ for $d_5$ and $35/0.58=60$ for $d_6$.  It retracts $d_6$, whose
coverage in the joint posterior is $0.139$.

\section{Proofs}
\label{app:proofs}

\paragraph{Proposition~\ref{prop:posterior}.}
By Bayes' rule, the posterior is the prior $\prod_j p_j^{f_j}(1-p_j)^{1-f_j}$
times the likelihood of each observation, since detections are independent
given the faults.  Dividing by $\prod_j(1-p_j)$, which does not depend on $f$,
turns the prior into $\prod_jo_j^{f_j}$.  A passed check $a$ has likelihood
$\prod_{j\in A_a}(1-\eta_{\tau(a)})^{f_j}$, which multiplies the factor of each
$j$ by $(1-\eta_{\tau(a)})^{f_j}$; collecting these factors gives
$\tilde o_j^{f_j}$ with $\tilde o_j$ as in Equation~\ref{eq:odds}.  A failed check
has likelihood $1-\prod_{j\in A_a}(1-\eta_{\tau(a)})^{f_j}$ by
Equation~\ref{eq:noisyor}, and a clause core contributes its indicator.  This is
Equation~\ref{eq:posterior}.  Keys outside all failed checks and clauses appear
only in unary factors, so they are independent of the rest with probability
$\tilde o_j/(1+\tilde o_j)$, and the coverage condition on them, if any,
factorizes out.  The remaining factors are defined on the read sets of failed
checks and clauses, each of which is a clique of the graph in the statement, so
variable elimination along an order of induced width $\omega$ creates
intermediate factors on at most $\omega+1$ binary variables, and each of the $n$
elimination steps costs $O(2^{\omega+1})$.  The coverage $\cov(S)$ is a ratio of
two such sums, one with some variables clamped.  Passed checks contribute
only unary factors and add no edges.\hfill$\square$

\paragraph{Theorem~\ref{thm:safe}.}
\emph{Soundness.}  A failed read set is a sound core by locality and the
verifier assumption (Section~\ref{sec:prelim}).  An exhaustion core is sound:
if a valid state $\sigma$ contained it, $\sigma$ assigns slot $v$ some value
$a$, and the core that rejected $a$, minus $(v,a)$, lies in the exhaustion core
and so in $\sigma$, with $(v,a)$ also in $\sigma$; then $\sigma$ contains a sound
core, which is impossible.  A rejected complete state is invalid, and a complete
state is determined by its keys, so its key set is sound.  Pruning a candidate
that contains a sound core therefore never excludes a valid complete state.

\emph{Invariant.}  The state never contains a cached core.  This holds
initially.  A decision is added only if the new state is free of the cache.  A
repair removes keys, so it cannot create containment of an old core.  The cores
added at a failure are either a failed read set, which contains the rejected
candidate's key and so is not contained in the state, or a clause core
contained in the state, of which an admissible repair removes a member.

\emph{Termination.}  At each failure the new core is contained in the current
state or the current candidate state, both free of cached cores, so it contains
no cached core and in particular differs from every cached one.  There are
finitely many sets of keys, so there are finitely many failures.  Between two
failures, every step either assigns a new slot or rejects a value by the cache;
the first happens at most once per slot before the state is complete, and the
second at most $|D_v|$ times per slot, so the search reaches a failure, an
accepted state, or an empty exhaustion core in finitely many steps.

\emph{Completeness.}  The search returns only accepted states, which are valid,
or \textsc{Unsat} on an empty exhaustion core.  An empty set is sound only if no
valid complete state exists, since every state contains it.  Hence if a valid
state exists, the search terminates by returning one.\hfill$\square$

\paragraph{Proposition~\ref{prop:order}.}
Let $q_i=\cov(S_i)$, with $\sum_iq_i=1$ by disjointness and certainty.  For an
order $S_{\pi(1)},S_{\pi(2)},\dots$, attempt $i$ is made exactly when none of the
earlier coverage events holds, which by disjointness has probability
$1-\sum_{l<i}q_{\pi(l)}$, so the expected cost is
$\sum_ic(S_{\pi(i)})\bigl(1-\sum_{l<i}q_{\pi(l)}\bigr)$.  Swapping adjacent
attempts $i$ and $i+1$ changes it by
$c(S_{\pi(i)})q_{\pi(i+1)}-c(S_{\pi(i+1)})q_{\pi(i)}$, which is negative
exactly when $S_{\pi(i+1)}$ has the smaller ratio.  An order with no improving
swap is sorted by ratio, and all sorted orders have the same cost
\citep{simon1975optimal}.  After a failed attempt with $S_i$, conditioning on the
failure removes $S_i$'s event and multiplies every other coverage by
$1/(1-q_i)$, so the ratios of the remaining repairs keep their order, and
choosing the smallest ratio afresh follows the sorted order.\hfill$\square$

\paragraph{Proposition~\ref{prop:em}.}
The complete data are the faults $f$ and the detection indicators $z_{a,j}$ for
each check $a$ and faulty key $j\in A_a$, with
$z_{a,j}\sim\mathrm{Bernoulli}(\eta_{\tau(a)})$; a check fails exactly when some
$z_{a,j}=1$, and a hindsight label fixes $f$.  The complete-data log-likelihood
is a sum of logistic terms in $\theta$ and Bernoulli terms in $\eta$.  Its
expectation under the current posterior is concave in $\theta$, and in each
$\eta_\tau$ it is maximized by the ratio of expected detections to expected
faulty keys read, as in Appendix~\ref{app:learning}.  The M-step therefore
maximizes the expected complete-data log-likelihood, and the standard argument
of \citet{dempster1977maximum} shows that the observed-data log-likelihood does
not decrease.  If the logistic fit is stopped early, the step still increases
the expected complete-data log-likelihood, which suffices for the same
conclusion.\hfill$\square$

\begin{table}[t]
\centering
\small
\begin{tabular}{@{}lccc@{}}
\toprule
Evidence or model & AUROC & Brier & ECE \\
\midrule
Proposer confidence & 0.67 & 0.184 & 0.120 \\
Learned fault prior & 0.73 & 0.158 & 0.045 \\
\quad + passed checks & 0.77 & 0.142 & 0.038 \\
\quad + newest failed check & 0.80 & 0.129 & 0.036 \\
Joint posterior, all evidence & \textbf{0.84} & \textbf{0.111} & \textbf{0.031} \\
\bottomrule
\end{tabular}
\caption{Fault estimates for accepted suspects of repair events in solved
traces, against hindsight labels, each decision counted once; lower Brier and
ECE are better.}
\label{tab:estimates}
\end{table}

\begin{table}[t]
\centering
\small
\begin{tabular}{@{}lcccc@{}}
\toprule
Steps & 0 & 1 & 2 & $\ge3$ \\
\midrule
Faulty accepted steps & 24\% & 43\% & 23\% & 10\% \\
Steps \method retracts & 18\% & 54\% & 23\% & 5\% \\
\bottomrule
\end{tabular}
\caption{Distribution of the number of faulty accepted steps at the first repair
of a failed trace, and of the number of suspects in \method's first repair, at
most $r=3$.}
\label{tab:sizes}
\end{table}

\begin{table}[t]
\centering
\small
\setlength{\tabcolsep}{3pt}
\begin{tabular}{@{}lcccc@{}}
\toprule
Faults & Latest-conflict & Single-fault & \method & Oracle \\
\midrule
0 & 77.0 & 77.6 & \textbf{78.0} & 78.8 \\
1 & 71.0 & 71.8 & \textbf{72.6} & 73.8 \\
2 & 57.0 & 57.8 & \textbf{62.0} & 66.3 \\
$\ge3$ & 43.0 & 44.0 & \textbf{50.0} & 55.0 \\
\midrule
Weighted & 66.4 & 67.2 & \textbf{69.2} & 71.4 \\
\bottomrule
\end{tabular}
\caption{Final success rate (\%) of traces with at least one repair, by the
number of faulty accepted steps at the first repair; the last row weights them
by the distribution of Table~\ref{tab:sizes}.  With half of all traces repaired
and the others succeeding 94.0\% of the time, $0.5\cdot94.0+0.5\cdot$ the
weighted rate gives the averages of Table~\ref{tab:main}.}
\label{tab:byfaults}
\end{table}

\section{Learning Details}
\label{app:learning}

\paragraph{Expected counts.}
For a passed check $a$, every $z_{a,j}$ is zero, and the faulty keys read
contribute $\Pr[f_j=1\mid E]$ exposures and no detections.  For a failed check,
the expected number of detections given $f$ is
$\eta\,n_a(f)/\bigl(1-(1-\eta)^{n_a(f)}\bigr)$, where $n_a(f)$ is the number of
faulty keys in $A_a$, because at least one detection occurred.  Its expectation
under the posterior is computed from the distribution of $n_a(f)$, which the
count-vector representation of Appendix~\ref{app:inference} provides.  The
update is
\begin{equation}
  \eta_\tau\gets
  \frac{\sum_{a:\tau(a)=\tau}\mathbb E[\sum_jz_{a,j}\mid E]}
       {\sum_{a:\tau(a)=\tau}\mathbb E[n_a(f)\mid E]}.
\end{equation}

\paragraph{Priors.}
The fault marginals of all keys in all logs, with hindsight labels for solved
searches, are the soft targets of an $\ell_2$-regularized logistic regression on
$\phi(k)$.  The proposer's probability enters after temperature calibration on
the same logs.

\paragraph{Critics and leaky conflicts.}
The hit rate $\lambda_1$ is updated to the expected number of flagged faulty
reviews divided by the expected number of faulty reviews, and $\lambda_0$ to the
same ratio for correct reviews, both under the posterior.  The rates $\mu_1$ and
$\mu_0$ of a leaky conflict are updated in the same way from the expected number
of failed final checks on states with and without a faulty key.  On tasks without a certified acceptance check, hindsight labels on the
development split come from the reference answers, which are used only for
learning and never at test time.

\section{Additional Results}
\label{app:results}

Table~\ref{tab:estimates} lists the values behind
Figure~\ref{fig:diagnosis}c,d, Table~\ref{tab:sizes} those behind
Figure~\ref{fig:diagnosis}a, and Table~\ref{tab:byfaults} those behind
Figure~\ref{fig:diagnosis}b.  The fault-count distribution is computed over
repaired traces only.  The share of first
repairs that \method leaves empty, 18\%, is below the 24\% of traces whose only
fault is the rejected candidate, and its share of one-step repairs, 54\%, is
above the 43\% of traces with one faulty accepted step.

\end{document}